\pdfoutput=1
\documentclass[letterpaper]{article} 
\usepackage[preprint]{aaai2027}
\usepackage[hyphens]{url}  
\usepackage{graphicx} 
\usepackage{natbib}  
\usepackage{caption} 
\usepackage{amsmath}
\usepackage{amssymb}
\usepackage{pifont}
\usepackage{booktabs}
\usepackage{array}
\usepackage{colortbl}
\usepackage{multirow}
\usepackage[ruled,vlined]{algorithm2e}
\usepackage{listings}
\usepackage{mdframed}
\DeclareCaptionStyle{ruled}{labelfont=normalfont,labelsep=colon,strut=off}
\newmdenv[
  backgroundcolor=black!3,
  linecolor=black!75,
  linewidth=1pt,
  roundcorner=6pt,
  innerleftmargin=14pt,
  innerrightmargin=14pt,
  innertopmargin=11pt,
  innerbottommargin=11pt,
  skipabove=10pt,
  skipbelow=10pt,
  splittopskip=11pt,
  splitbottomskip=11pt
]{promptbox}

\title{MAGNET: Accurate and Efficient Multi-Hop Question Answering via Evidence-Conditioned State Tracking}
\author{Boou Jiang, Yichen Hao, Xiangyu Zou\corresponding, Wen Xia}
\affiliations{
    Harbin Institute of Technology, Shenzhen, China
}

\begin{document}

\maketitle

\begin{abstract}
Multi-hop question answering requires large language models (LLMs) to combine evidence distributed across long contexts.
Existing approaches face an accuracy--efficiency dilemma. 
\ding{182} Efficient static rerankers often yield lower QA accuracy because their evidence focus cannot adapt as intermediate facts are resolved.
\ding{183} By contrast, interleaved retrieval--reasoning approaches provide this adaptivity through repeated reasoning generation, but incur substantially higher latency.

We propose \textsc{Magnet}, a multi-hop QA reranker designed to improve this trade-off.
The key observation is that evidence selected at one hop can form a grounded evidence state that conditions attention-based selection at the next, enabling lightweight hop-to-hop adaptation.
This progressively redirects later hops toward complementary evidence and organizes them into a reasoning-compatible order without generating intermediate rationales, while keeping the candidate passage prefix static for KV reuse.

Experiments on four LLMs and two widely used multi-hop QA benchmarks suggest that
\textsc{Magnet} Pareto-dominates in most cases. Over all settings, it cuts
end-to-end latency by 55.7\% over IRCoT (+14.6\% F1 over ICR), and our
materialization-free vLLM realization (\emph{Flash-LSE}) speeds up online serving
(excluding decomposition) $5.0\times$ to 2.16\,s/query.
\end{abstract}


\section{Introduction}

Many useful QA problems cannot be solved by locating a single evidence sentence. Questions over
collections of reports, articles, and other documents often require identifying an
intermediate entity, using it to locate another fact, and combining the resulting evidence
into a final answer~\cite{bai2024longbench}. Multi-hop question answering formalizes
this common information need by requiring models to connect evidence distributed across
multiple passages~\cite{yang2018hotpotqa,multihopqadataset,trivedi2022musique}.

The individual facts may be easy to retrieve or answer in isolation, yet connecting them
remains difficult. MuSiQue reports a 30-point F1 drop for a single-hop model when properly
connected reasoning is required, together with a human--model gap three times larger than
that of earlier multi-hop datasets~\cite{trivedi2022musique}.
At this performance level, a system cannot be trusted without task-specific validation, even when
it can answer simpler questions reliably.
Long-context LLMs appear to offer a direct solution because they can place many candidate
passages in a single prompt. Yet evidence availability does not guarantee evidence
usability. Reasoning performance can change substantially when the same evidence is
organized differently, and a reasoning-compatible order can make the required connections
easier to recover during answer generation~\cite{chen2024premise}. Long-context LLMs also use relevant information unevenly across a
prompt~\cite{liu2024lost,hsieh2024found}, so a useful context highlights and orders
evidence for each hop.

Accuracy, however, is only one side of a usable multi-hop QA pipeline. Long prompts already
incur substantial prefill cost~\cite{liu2025retrievalattention}, while methods that
interleave retrieval with generated reasoning add multiple autoregressive decoding rounds
before the final answer~\cite{trivedi2023interleaving}. These rounds may improve evidence
acquisition, but their latencies accumulate along the reasoning chain. A method that obtains
higher F1 only by repeatedly invoking the LLM may be unattractive for interactive or
high-throughput deployment. \textbf{We therefore treat final-answer accuracy and end-to-end latency as joint objectives} rather than evaluating evidence organization by accuracy alone.
Two representative approaches expose this accuracy--latency tension.
\ding{182} Static attention-based rerankers (e.g., ICR~\cite{chen2025attention}) avoid generating ranking decisions or intermediate rationales. They
calibrate the attention received by passage tokens and aggregate the resulting signal
into a relevance score, producing a ranking without autoregressive decoding.
This design is efficient, but every passage is evaluated against
the same static question.
\ding{183} Interleaved retrieval--reasoning approaches (e.g., IRCoT~\cite{trivedi2023interleaving}) instead
alternate retrieval with generated reasoning steps. Each step updates the reasoning trace
and guides the next retrieval call, providing an adaptive information need at the cost of
repeated generation. Usually, IRCoT achieves higher downstream F1 than ICR, but requires substantially greater end-to-end latency.
This system-level trade-off exposes a more specific bottleneck: efficiently organizing
evidence for multi-hop reasoning. Table~\ref{tab:motivation_diagnostic} summarizes our MuSiQue evaluation across four backbone LLMs (see \S~\ref{sec:Evaluations} for detailed setup). 
Recall@5 measures how much gold evidence
appears among the five highest-ranked passages, while OrderCorrectRate measures the
percentage of rankings in which the gold passages follow the annotated reasoning sequence.
ICR obtains substantially higher Recall@5 than IRCoT (75.9\% versus 54.1\%), but IRCoT
achieves a higher OrderCorrectRate (38.7\% versus 31.2\%) and higher F1 (0.404 versus
0.349). That IRCoT attains higher F1 despite lower top-five evidence coverage suggests
that coverage alone is insufficient: \textbf{a reasoning-compatible order matters for LLMs to exploit
evidence.} 
However, \textbf{acquiring this order is costly.} For example, IRCoT obtains this adaptive organization
through repeated reasoning generation and retrieval, raising latency from 10.5 to 33.3
seconds per sample. Therefore, \textbf{the central challenge} is to construct a reasoning-compatible evidence order without paying autoregressive cost (e.g., IRCoT).

\textbf{The key opportunity} lies in obtaining hop-to-hop adaptivity through lightweight
attention scoring conditioned on grounded evidence. Multi-hop evidence selection
requires an evolving state as intermediate information is resolved, but this state
need not be expressed as a newly generated natural-language rationale at every hop.
Instead, grounded clues extracted from previously selected passages can condition
the query for the next subquestion, allowing attention scores to redirect selection
toward the complementary evidence needed at subsequent hops.
Accordingly, we propose \textsc{Magnet}, a multi-hop evidence reranker
that realizes this opportunity. After a one-time question decomposition,
\textsc{Magnet} updates its evidence focus at each hop through attention-based
reranking rather than generating a new rationale. \ding{182} Its
\emph{Progressively Conditioned Evidence Highlighting} (PCEH) assigns passages
selected at one reasoning step to that hop, removes them from the remaining
pool, and uses their fine-grained evidence to condition the next relevance
estimate. This redirects later steps toward unresolved, complementary
evidence. \ding{183} During final context construction,
\emph{Dependency-Aligned Evidence Ordering} (DAEO) arranges the hop-specific
passage groups according to the serialized subquestion sequence, while
\emph{Evidence-Trace Injection} (ETI) exposes the grounded evidence states as a
compact trace before the original question. Together, these components improve evidence utilization without repeated autoregressive
reasoning, keeping latency practical.

Across four open-source LLMs and two multi-hop QA benchmarks, \textsc{Magnet}
Pareto-dominates in most settings: it cuts Hugging Face (HF) end-to-end latency by
55.7\% over IRCoT (+14.6\% F1 over ICR), and its \emph{Flash-LSE} vLLM scorer achieves
a $5.0\times$ online speedup (2.16\,s/query, excluding decomposition) without attention
materialization.


\begin{table*}[t]
\centering
{\small
\setlength{\tabcolsep}{1mm}
\begin{tabular}{lccccccc}
\toprule
& \multicolumn{2}{c}{\textbf{End-to-End Outcome}} &
\multicolumn{5}{c}{\textbf{Evidence-Organization Diagnostic}} \\
\cmidrule(lr){2-3}\cmidrule(lr){4-8}
\textbf{Method} & \textbf{F1 $\uparrow$} & \textbf{Latency (s) $\downarrow$} &
\textbf{SeqNDCG@5 $\uparrow$} &
\textbf{OrderedChain@5 $\uparrow$} & \textbf{OrderCorrectRate $\uparrow$} &
\textbf{OrderInversions $\downarrow$} & \textbf{Recall@5 $\uparrow$} \\
\midrule
ICR   & 0.349 & \textbf{10.5} & \textbf{0.428} & \textbf{18.4\%} &
31.2\% & 1.59 & \textbf{75.9\%} \\
IRCoT & \textbf{0.404} & 33.3 & 0.350 & 7.5\% &
\textbf{38.7\%} & \textbf{1.22} & 54.1\% \\
\bottomrule
\end{tabular}
}
\caption{Accuracy--latency and evidence-organization trade-offs between ICR and IRCoT on MuSiQue. ICR is faster and achieves higher Recall@5, whereas IRCoT achieves higher F1 and better full-ranking order consistency. Metrics are explained in \S~\ref{sec:Evaluations}.}
\label{tab:motivation_diagnostic}
\end{table*}

\section{Background and Motivation}
\label{sec:motivation}

\noindent\textbf{Evidence Usability and End-to-End Accuracy.}
Multi-hop QA remains difficult even when the supporting passages are already present in
the context. A correct answer depends on a chain of facts: one passage identifies an
intermediate entity, another resolves a property of that entity, and a later passage
supplies the information needed for the final answer. The model must recognize and combine
all of them. Overlooking one passage or failing to connect it with the others breaks the
reasoning chain even though no required information is absent from the input.
Long contexts make this problem more pronounced. A passage that directly repeats an entity
or relation from the question can appear immediately relevant, while complementary evidence
may become meaningful only after an intermediate fact has been established. Relevant
information is also used unevenly across a prompt~\cite{liu2024lost,hsieh2024found}, and
rearranging a fixed set of premises can change reasoning accuracy~\cite{chen2024premise}.
These observations motivate organizing the available evidence so
that the resulting context better supports the required reasoning sequence.
We use \emph{evidence organization} to describe the construction of a
reasoning-compatible context from the available passages. The resulting context is
evaluated through both downstream answer quality and evidence-organization diagnostics.
These diagnostics characterize whether supporting evidence is retained and arranged
consistently with the reasoning sequence rather than serving as separate objectives.

\noindent\textbf{Accuracy--Latency Trade-off in Existing Approaches.}
Evidence pipelines obtain accuracy through different amounts and types of LLM computation.
Static attention-based rerankers (e.g., ICR~\cite{chen2025attention}) calibrate the attention from the question to the passage tokens and aggregate the resulting signal into a relevance score, producing a ranking without autoregressive decoding.
This design is efficient, but every passage is evaluated against the same static question.
Interleaved retrieval--reasoning approaches (e.g., IRCoT~\cite{trivedi2023interleaving}) instead alternate retrieval with generated reasoning steps. Each step updates the reasoning trace and guides the next retrieval call.
IRCoT obtains higher downstream F1 than ICR in our evaluation, but its cost grows with
repeated retrieval and autoregressive generation.
However, a practical evidence pipeline must improve the final answer without making these intermediate operations prohibitively expensive.

Table~\ref{tab:motivation_diagnostic} connects end-to-end outcomes with complementary
evidence-organization diagnostics. F1 measures final-answer quality, while latency covers
the complete pipeline through answer generation. Recall@5 measures gold-evidence coverage
among the five highest-ranked passages. SeqNDCG@5 and OrderedChain@5 measure consistency
with the annotated reasoning sequence, while OrderCorrectRate and OrderInversions summarize
the same consistency over the complete ranking.
ICR operates at 0.349 F1 and 10.5 seconds per sample, whereas IRCoT reaches 0.404 F1 at
33.3 seconds per sample. The evidence diagnostics provide a complementary view of the two
systems. ICR obtains higher Recall@5, SeqNDCG@5, and OrderedChain@5, whereas IRCoT obtains
higher OrderCorrectRate and fewer OrderInversions. These metrics describe different aspects
of evidence organization and are not intended as a causal decomposition of the end-to-end
F1 difference. The comparison instead motivates a method that preserves broad evidence coverage while
building a reasoning-compatible order without repeated generation.

\noindent\textbf{Motivation: Grounded Evidence as State.}
The comparison above reveals a missing operating point between static reranking and
generated reasoning. Multi-hop evidence selection needs a state that changes after each
reasoning step, but this state does not have to be decoded as natural language. Evidence
selected at earlier hops already provides a grounded record of what has been resolved.

\textbf{Our key idea} is to condition attention scoring for each subquestion on clues
from the preceding hop. A selected passage may contain the bridge entity or fact
needed next. Reusing such clues as a dynamic state directs each hop toward
complementary evidence and produces evidence groups in dependency order without
generating a rationale at each hop.

\section{Methodology}
\label{sec:methodology}

\begin{figure*}[!t]
\centering
\includegraphics[width=\textwidth]{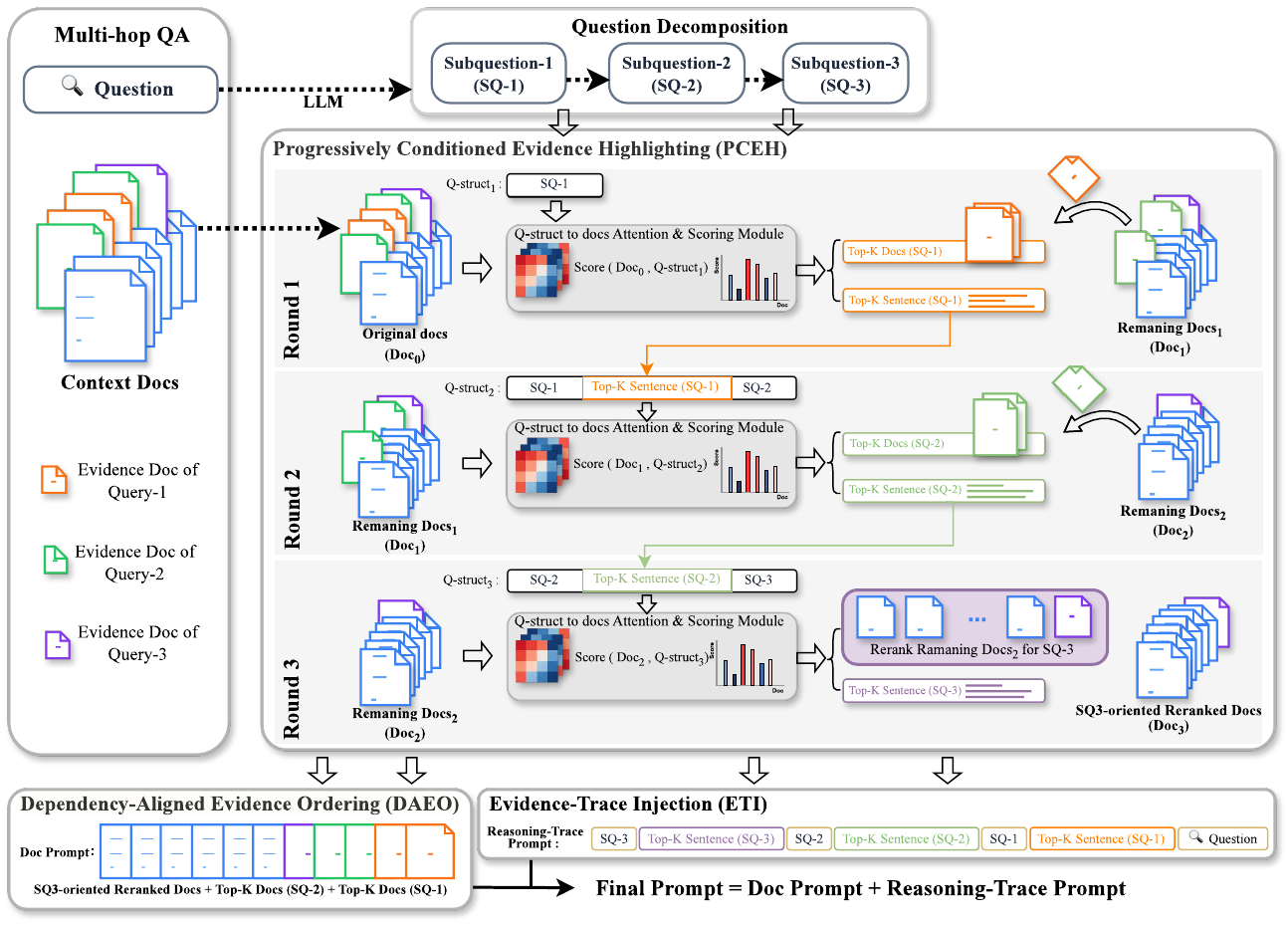}
\caption{Overview of \textsc{Magnet}.}
\label{fig:method}
\end{figure*}

\noindent\textbf{Overview and Problem Setup.}
Given a multi-hop question \(q\), let
\(\mathcal{D}=\{d_1,\ldots,d_N\}\) denote its \(N\) candidate passages. 
Our goal is to construct an organized context \(C^\star\) for a decoder-only answer model. 
We do not modify the model parameters or generate an intermediate rationale at every retrieval step. 
Instead, \textsc{Magnet} only changes which passages are foregrounded at each reasoning
hop and how the resulting evidence is organized in the final prompt.

We propose \textsc{Magnet}, as illustrated in Figure~\ref{fig:method}.
\ding{182} It begins with a one-time question decomposition that converts \(q\) into semantically complete subquestions and serializes them in processing order. 
\ding{183} Progressively Conditioned Evidence Highlighting (PCEH) then traverses this sequence. 
At each intermediate hop, PCEH scores the remaining passage pool, assigns the highest-scoring passages to the current hop, extracts grounded clues, and removes the selected passages from the pool. 
At the final hop, PCEH ranks the remaining passages and extracts the final grounded evidence state. 
PCEH outputs the hop-specific selected passage batches, grounded evidence states from all hops, and the final remaining-passage ranking. 
\ding{184} Two context-construction operations consume these outputs. 
Dependency-Aligned Evidence Ordering (DAEO) combines the final ranking and selected batches into a reasoning-compatible order, whereas Evidence-Trace Injection (ETI) serializes the grounded states into a compact trace placed before the original question.

For analysis, let \(H\) denote the number of reasoning hops and let
\(\mathcal{E}_i^\star\subseteq\mathcal{D}\) denote the unknown passages required at hop
\(i\). The complete supporting set is
\(\mathcal{E}^\star=\bigcup_{i=1}^{H}\mathcal{E}_i^\star\).
\ding{182} The PCEH module aims to identify evidence
from the different \(\mathcal{E}_i^\star\), and associates the selected passages
with the corresponding subquestions. 
\ding{183} DAEO then combines these hop-specific
groups and the final remaining-passage ranking into a reasoning-compatible
order in \(C^\star\). 
\ding{184} ETI serves a different role: it exposes the grounded
evidence state associated with each subquestion directly to the answer model.

\noindent\textbf{1. Question Decomposition.}
The decomposition LLM generates and orders semantically complete subquestions
\[
\mathcal{Q}=(q_1,q_2,\ldots,q_H),
\]
where each \(q_i\) (\(i<H\)) specifies one information need and \(q_H=q\) is the
original question, without answering them. PCEH uses each \(q_i\) to focus passage
scoring and pass grounded clues to the next hop, while DAEO orders the selected groups
and ETI pairs each subquestion with its evidence state.

\noindent\textbf{2. Progressively Conditioned Evidence Highlighting.}
PCEH maintains a remaining passage pool and a grounded evidence state. At each hop, it
scores the remaining pool and extracts one grounded sentence from each top-scoring
passage. At each intermediate hop, PCEH assigns the selected passages to that hop and
removes them from the pool, shifting focus while preventing repeated selection.

\emph{\ding{182} State-Conditioned Attention Scoring.}
Let \(\mathcal{R}_1=\mathcal{D}\) be the initial remaining passage pool. For the first
hop, the reranking query is simply \(q_1\). For a later hop \(i\), let
\(\mathcal{S}_{i-1}\) be the fine-grained evidence extracted from the preceding hop.
PCEH constructs the hop-conditioned query
{\small
\begin{equation}
r_i =
\begin{cases}
q_1, & i=1,\\
\operatorname{Concat}\!\left(q_{i-1},\mathcal{S}_{i-1},q_i\right),
& 2\leq i\leq H.
\end{cases}
\label{eq:conditioned_query}
\end{equation}}
The preceding subquestion states what was being resolved, while
\(\mathcal{S}_{i-1}\) supplies the grounded entity or fact that was found. Together with
the current subquestion, they make the unresolved information need more explicit without
requiring a generated chain-of-thought step.
State-Conditioned Attention Scoring (SCAS) estimates passage relevance without
decoding a ranking decision. It encodes each passage once and keeps its KV blocks
at a fixed position across hops---making \textsc{Magnet} naturally friendly to prefix
caching in serving engines (detailed below). At hop \(i\), a block mask restricts \(r_i\)
to passages in \(\mathcal{R}_i\). Let \(a_{i,t}\) denote the attention received by
passage token \(t\), averaged over query tokens, heads, and layers. The content-free
score \(a_{\emptyset,t}\) uses the same average with \(q_{\emptyset}=\text{``N/A''}\)
in place of \(r_i\). Their difference
\begin{equation}
\widetilde{a}_{i,t}=a_{i,t}-a_{\emptyset,t}
\label{eq:scas_token_score}
\end{equation}
reduces query-independent attention biases~\cite{hsieh2024found}. For a passage \(d\), let
\(\mu_{i,d}\) and \(\sigma_{i,d}\) denote the mean and standard deviation of its
calibrated token scores. SCAS computes a passage score
{\small
\begin{equation}
s_i(d)=
\sum_{t\in T(d)}
\mathbf{1}\!\left[
\widetilde{a}_{i,t}>\mu_{i,d}-2\sigma_{i,d}
\right]\widetilde{a}_{i,t},
\label{eq:scas_passage_score}
\end{equation}}
where \(T(d)\) is the token set of \(d\)~\cite{chen2025attention}. By applying the same state-conditioned token
signal at both passage and sentence granularity, SCAS couples hop-specific passage
selection with the grounded clues transferred to the next reasoning step.

\emph{\ding{183} Progressive Selection and Pool Update.}
For every intermediate hop \(i<H\), PCEH selects the \(K_d\) highest-scoring passages
from the current remaining pool:
\begin{equation}
\mathcal{B}_i =
\operatorname{TopK}_{d\in\mathcal{R}_i}
\bigl(s_i(d),K_d\bigr).
\label{eq:passage_batch}
\end{equation}
We retain the selected batch as an ordered list
\(\mathcal{B}_i=(d_{i,1},\ldots,d_{i,K_d})\), where
\(s_i(d_{i,1})\geq\cdots\geq s_i(d_{i,K_d})\), assign it to subquestion
\(q_i\), and remove the selected passages from the remaining pool before the
next hop:
\begin{equation}
\mathcal{R}_{i+1}
=
\mathcal{R}_i\setminus\{d_{i,1},\ldots,d_{i,K_d}\}.
\label{eq:pool_update}
\end{equation}
This update associates \(\mathcal{B}_i\) with the subquestion that selected it,
which DAEO later uses for ordering, and prevents the same passages from
occupying the Top-\(K_d\) selections of later hops.

The final node \(q_H=q\) follows the same scoring and evidence-extraction procedure. It
uses the last conditioned query \(r_H\) to score the remaining pool
\(\mathcal{R}_H\), producing a descending
\(q_H\)-oriented ranking \(\pi_H\) of all passages that remain in the pool. Its Top-\(K_d\) passages form an extraction-only batch \(\mathcal{B}_H\) for
\(\mathcal{S}_H\); unlike earlier batches, \(\mathcal{B}_H\) stays within \(\pi_H\)
rather than being separated.

\emph{\ding{184} Fine-Grained Evidence Extraction.}
A selected passage may contain both the bridge fact needed by the next hop and substantial
unrelated text. Passing the complete passage forward would obscure which part of the
previous information need has been resolved. PCEH therefore converts token-level
attention signals into a small set of grounded sentences.

For a sentence \(u\) in a selected passage \(d\in\mathcal{B}_i\), tokenizer offsets
give its token span \(T(u)\). We aggregate its SCAS scores as
{\small
\begin{equation}
s_i^{\mathrm{sent}}(u)=
\sum_{t\in T(u)}
\mathbf{1}\!\left[
\widetilde{a}_{i,t}>\mu_{i,d}-2\sigma_{i,d}
\right]\widetilde{a}_{i,t}.
\label{eq:sentence_score}
\end{equation}}
PCEH retains the highest-scoring sentence in each selected passage,
\begin{equation}
u_i^\star(d)
=
\arg\max_{u\in\operatorname{Sent}(d)}
s_i^{\mathrm{sent}}(u),
\qquad d\in\mathcal{B}_i,
\label{eq:best_sentence}
\end{equation}
and forms the ordered grounded evidence state
\begin{equation}
\mathcal{S}_i
=
\left(
u_i^\star(d_{i,1}),\ldots,u_i^\star(d_{i,K_d})
\right).
\label{eq:clue_set}
\end{equation}
We use one sentence per selected passage, corresponding to \(K_s=1\), in all
experiments.
We call \(\mathcal{S}_i\) a grounded evidence state because every clue is copied verbatim
from a selected candidate passage.
For \(i<H\), PCEH serializes the
preceding subquestion \(q_i\), the ordered clue sequence \(\mathcal{S}_i\), and the next
subquestion \(q_{i+1}\) using fixed field delimiters. This state makes the previously
selected evidence explicit while preserving a direct link to its source passages.
Equation~\ref{eq:conditioned_query} completes the progressive loop. The final state
\(\mathcal{S}_H\) is retained for evidence-trace construction.

\emph{\ding{185} Why conditioning can improve evidence selection.}
Conditioning is useful when an extracted sentence contains a bridge entity or fact that
narrows the information need of a dependent hop. PCEH does not assume that every extracted
clue is informative or that the attention scorer is optimal. Instead, it uses grounded
sentences as an evidence state and evaluates their effect empirically through
evidence-organization and downstream QA results.
DAEO and ETI construct the answer context from PCEH's passage batches,
grounded evidence states, and final ranking.

\noindent\textbf{3. Dependency-Aligned Evidence Ordering.}
PCEH produces the final remaining-passage ranking \(\pi_H\) and the
hop-specific selected passage batches
\(\mathcal{B}_1,\ldots,\mathcal{B}_{H-1}\). DAEO combines these outputs into
the reasoning-compatible order used by the answer model. For an ordered list
\(\pi=(d_1,\ldots,d_n)\), define
\(\operatorname{Rev}(\pi)=(d_n,\ldots,d_1)\). The final passage block is
\begin{equation}
\mathcal{D}^{\star}
=
\operatorname{Rev}(\pi_H)
\mathbin{\Vert}
\operatorname{Rev}(\mathcal{B}_{H-1})
\mathbin{\Vert}\cdots\mathbin{\Vert}
\operatorname{Rev}(\mathcal{B}_1),
\label{eq:passage_assembly}
\end{equation}
where \(\Vert\) denotes concatenation. DAEO uses the serialized subquestion sequence and
hop-specific SCAS priorities to construct a reasoning-compatible passage order.

\noindent\textbf{4. Evidence-Trace Injection.}
DAEO controls where complete passages appear, whereas ETI controls how the grounded evidence states are exposed to the answer model. ETI serializes each
subquestion together with the clues copied from its selected
passages:
\begin{equation}
\tau =
[q_H;\mathcal{S}_H]
\mathbin{\Vert}
[q_{H-1};\mathcal{S}_{H-1}]
\mathbin{\Vert}\cdots\mathbin{\Vert}
[q_1;\mathcal{S}_1],
\label{eq:evidence_trace}
\end{equation}
The complete context is then
\begin{equation}
C^\star =
\mathcal{D}^{\star}
\mathbin{\Vert}
\tau
\mathbin{\Vert}
q.
\label{eq:final_context}
\end{equation}
The trace records which grounded clues were associated with the decomposed
subquestions in the reasoning-compatible layout shown in Figure~\ref{fig:method},
while the original question remains unchanged as the final
instruction. Because every clue in \(\tau\) is copied verbatim, ETI exposes the evidence state
without generating rationales and can be evaluated independently of DAEO.

\noindent\textbf{5. Complexity and Prefix-Friendly Serving Realization.}
We count newly processed tokens under document-level KV caching. Let \(H\leq5\)
be the number of hops and
\(L_{\mathcal{D}}=\sum_{d\in\mathcal{D}}|d|\) the total length of the candidate
passages. Let \(L_{\mathrm{dec}}^{\mathrm{in}}\) and
\(L_{\mathrm{dec}}^{\mathrm{out}}\) denote the input and generated-output lengths of the
one-time question decomposition. At hop \(i\), let \(L_Q^{i}=|r_i|\) be the conditioned
query length, and let \(L_{\emptyset}=|q_{\emptyset}|\) be the content-free query length.
Because pool updates are logical rather than physical, the hop-specific block mask
excludes selected passages without recomputing their KV states:
{\small
\begin{equation}
C_{MAGNET} = L_{\mathrm{dec}}^{\mathrm{in}} + L_{\mathrm{dec}}^{\mathrm{out}} + \sum_{i=1}^{H}
   \left(L_Q^{i}+L_{\emptyset}\right) + L_{\mathcal{D}}.
\label{eq:magnet_complexity}
\end{equation}}
The document length \(L_{\mathcal{D}}\) appears once because all hops reuse its KV
states. In long-context workloads, \(H\) is bounded and queries are short relative to
candidate passages, so
{\small
\begin{equation}
L_{\mathrm{dec}}^{\mathrm{in}} + L_{\mathrm{dec}}^{\mathrm{out}} + \sum_{i=1}^{H}
   \left(L_Q^{i}+L_{\emptyset}\right) \ll L_{\mathcal{D}},
\label{eq:magnet_relative_overhead}
\end{equation}}
while score aggregation, clue extraction, pool updates, DAEO, and ETI add only linear
or sorting work with no extra LLM calls.

Crucially, this structure makes \textsc{Magnet} \emph{naturally friendly to prefix
caching} in serving engines like vLLM~\cite{kwon2023pagedattention}: the long document
prefix \(\mathcal{D}\) remains static and position-invariant across the ``N/A'' baseline
and all \(H\) hops, while only the short query suffix (\(r_i\) or \(q_{\emptyset}\))
varies, amortizing document prefill over a single cached prefix.

Production serving engines, however, pair PagedAttention with fused kernels such as
FlashAttention-3~\cite{shah2024flashattention3}, which output \(PV\) without
materializing the \(M\times S\) attention matrix (\(M\) query tokens, sequence length
\(S\)). A naive PyTorch SCAS scorer must therefore gather non-contiguous paged keys,
expand them across grouped-query attention (GQA) heads, and materialize per-head
logits and probabilities in HBM, causing substantial memory traffic. Our
\emph{Flash-LSE} scorer eliminates this materialization by capturing the FP32 row-wise
log-sum-exp \(\lambda_j=\log\sum_{u=1}^{S}\exp(X_{ju})\) already computed by
FlashAttention-3 during the regular prefill forward pass (for scaled, causally masked
dot products \(X_{jt}\)), requiring no extra attention pass. Because automatic prefix
caching skips cached prefix tokens, the worker bounds prefix-cache hits to preserve
full uncached coverage of the query suffix and maps each scoring query position to its
uncached prefill row, expressing the per-key column score as
\begin{equation}
R_t = \frac{1}{M}\sum_{j=1}^{M}\exp\bigl(X_{jt}-\lambda_j\bigr).
\label{eq:vllm_column_score}
\end{equation}
A fused Triton kernel parallelizes over layers, KV-head groups, and key tiles: it reads
paged KV blocks directly without key gathering, shares each key tile across query heads
within a GQA group, streams over query tiles in one \(QK^\top\) pass, normalizes logits
on-chip with \(\lambda_j\), and reduces over all \(M\) query tokens in registers before
writing one scalar per key, layer, and head (matching \(a_{i,t}\) up to a
model-constant scale in exact arithmetic). A second Triton kernel fuses ``N/A''
calibration (Equation~\ref{eq:scas_token_score}), passage statistics, thresholding, and
summation (Equation~\ref{eq:scas_passage_score}) on GPU. Rather than transferring all
token scores per hop, the worker returns compact passage scores and fetches token
scores only for the Top-\(K_d\) selected passages \(\mathcal{B}_i\) for sentence
extraction (Equation~\ref{eq:sentence_score}).

\section{Evaluations}
\label{sec:Evaluations}

\noindent\textbf{Datasets.}
We use two LongBench~\cite{bai2024longbench} datasets:
\textbf{2WikiMultiHopQA} (2WikiMQA)~\cite{multihopqadataset} (explicit causal chains,
2--4 hops) and \textbf{MuSiQue}~\cite{trivedi2022musique} (shortcut-free subquestion
chains, up to 4 hops).

\noindent\textbf{Experiment Setups.}
We choose four representative open-source LLMs as backbone models: Qwen3-8B
\cite{qwen2025qwen3}, Meta-Llama-3.1-8B-Instruct \cite{dubey2024llama},
Qwen3-14B \cite{qwen2025qwen3}, and DeepSeek-R1-Distill-Qwen-14B \cite{deepseekai2025deepseekr1}.
For every experimental configuration, the same backbone model is used for both question decomposition and answer generation. 
All experiments use a single NVIDIA H100 (80GB) GPU. In the main evaluation,
we compare MAGNET with PRP~\cite{qin2024large}, ICR~\cite{chen2025attention},
IRCoT~\cite{trivedi2023interleaving}, and CoRe~\cite{yu-etal-2025-unleashing}
under the same software configuration. We report LongBench answer
F1~\cite{bai2024longbench} and mean end-to-end latency from input processing
through short-answer generation.

\begin{figure}[!t]
\centering
\includegraphics[width=\columnwidth]{%
  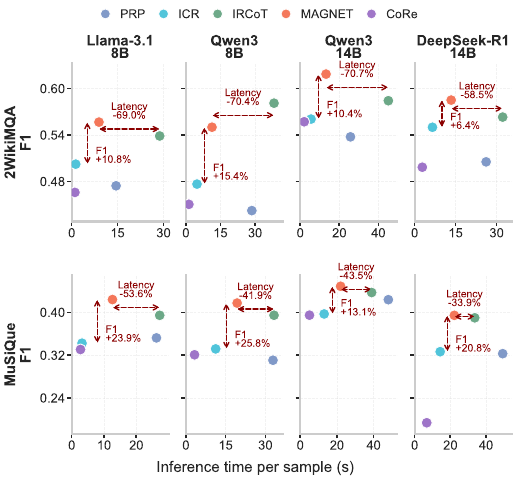}
\caption{End-to-end F1 and average latency per sample on 2WikiMQA and MuSiQue across four backbone LLMs.}
\label{fig:tradeoff}
\end{figure}

\noindent\textbf{End-to-End Evaluation.}
We jointly evaluate answer quality and inference efficiency across eight backbone--dataset settings. Figure~\ref{fig:tradeoff} compares MAGNET with PRP, ICR, IRCoT, and CoRe.
Generally, MAGNET Pareto-dominates in most cases.
ICR and CoRe occupy lower-latency but lower-accuracy operating points: MAGNET achieves higher F1 than both, increasing macro-average F1 by 6.36 points (14.6\% relative) over ICR.
IRCoT is the strongest competing method in answer quality, but incurs substantially higher inference cost.
MAGNET requires less latency than IRCoT in all eight settings and achieves higher F1 in seven, cutting mean end-to-end latency by 55.7\%.
Overall, MAGNET attains the highest F1 in seven of eight settings with a stronger
accuracy--latency balance (additional F1 and latency breakdowns in Appendices~\ref{app:e2e_results} and~\ref{app:latency_breakdown}).

\begin{figure}[!t]
\centering
\includegraphics[width=\columnwidth]{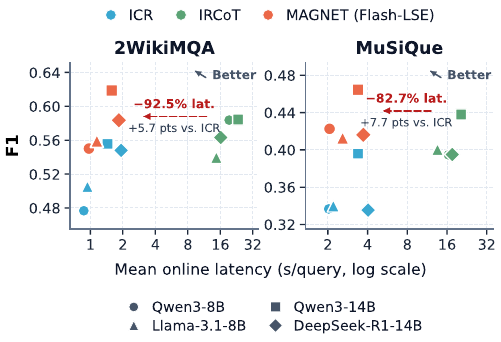}
\caption{Answer F1 and mean online latency on vLLM (200 questions/dataset; MAGNET uses Flash-LSE; log scale).}
\label{fig:vllm_accuracy_latency}
\end{figure}

\noindent\textbf{vLLM Serving Evaluation.}
We evaluate MAGNET (Flash-LSE) on vLLM~\cite{kwon2023pagedattention} against
same-engine ICR and IRCoT across all four backbones and 200 questions/dataset on one
H100 (80GB) GPU (FP16, TP=1, FlashAttention-3, prefix caching, 32K window, cold
starts). Online latency measures wall-clock time for evidence selection and greedy QA
(\(\le 32\) tokens) with precomputed decompositions (same convention for HF).

As shown in Figure~\ref{fig:vllm_accuracy_latency}, porting MAGNET from HF to vLLM
with Flash-LSE achieves a \(5.0\times\) mean online speedup (10.78\,s to 2.16\,s;
\(1.5\)--\(8.2\times\) across settings) while lifting mean F1 from 0.4995 to 0.5035. On
the same vLLM engine, MAGNET improves F1 by 6.68 points over ICR (0.4367) at similar
latency (2.16\,s vs.\ 2.10\,s, +2.6\%) and by 1.61 points over IRCoT (0.4874) with
87.8\% lower latency (vs.\ 17.70\,s). Within vLLM, replacing the materialized PyTorch
scorer (2.37\,s) with Flash-LSE cuts mean online latency by 9.4\% (6.9--12.1\%)
and selection latency by 10.3--20.0\% at matching F1 (0.5035 vs.\ 0.5043).

\begin{figure*}[!t]
\centering
\includegraphics[width=0.86\linewidth]{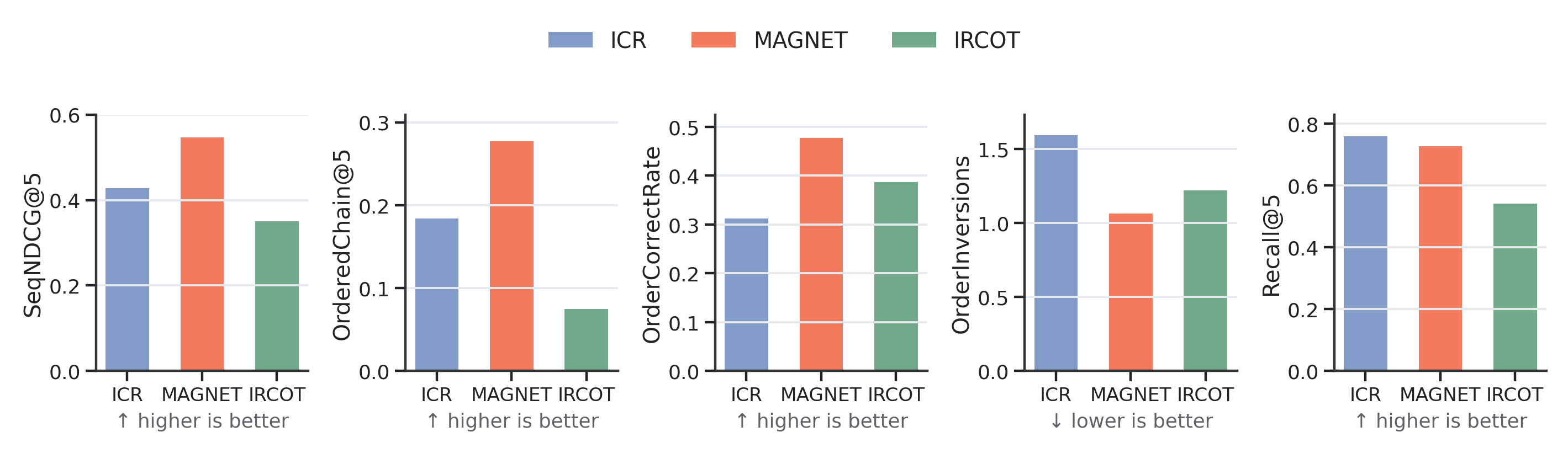}
\caption{Comparison among ICR, IRCoT, and MAGNET on MuSiQue evidence-organization metrics (macro average over four backbones and 2-, 3-, and 4-hop subsets; higher is better except OrderInversions).}
\label{fig:evidence_ordering_global}
\end{figure*}

\noindent\textbf{Evidence Organization Analysis.}
We evaluate how different approaches organize the supporting evidence. 
In this part, we only evaluate MAGNET and its main competitors (i.e., ICR and IRCoT), while PRP and CoRe are excluded because of their lower performance in Figure~\ref{fig:tradeoff} and the space limit.
We use five complementary metrics in this part. \textbf{Recall@5} measures gold-evidence coverage among the five highest-ranked passages. Within these passages, \textbf{SeqNDCG@5} rewards evidence that appears early and respects the annotated reasoning order, whereas \textbf{OrderedChain@5} requires the complete evidence chain to appear in the correct order. Over the full ranking, \textbf{OrderCorrectRate} measures the fraction of rankings that preserve the complete annotated sequence, while \textbf{OrderInversions} counts pairwise ordering errors.

As shown in Figure~\ref{fig:evidence_ordering_global}, 
MAGNET outperforms both ICR and IRCoT across all four order-aware metrics. 
Most notably, it increases OrderCorrectRate from 31.2\% with ICR and 38.7\% with IRCoT to 47.7\%. 
This improvement does not require sacrificing broad evidence coverage: MAGNET obtains 72.8\% Recall@5, only 3.1 points below ICR and 18.7 points above IRCoT. 
These results show that MAGNET largely preserves the strong evidence recall of static
attention-based reranking while producing a substantially more reasoning-compatible
evidence order (formal definitions and details in Appendix~\ref{app:evidence}).

\begin{figure}[!t]
\centering
\includegraphics[width=0.96\columnwidth]{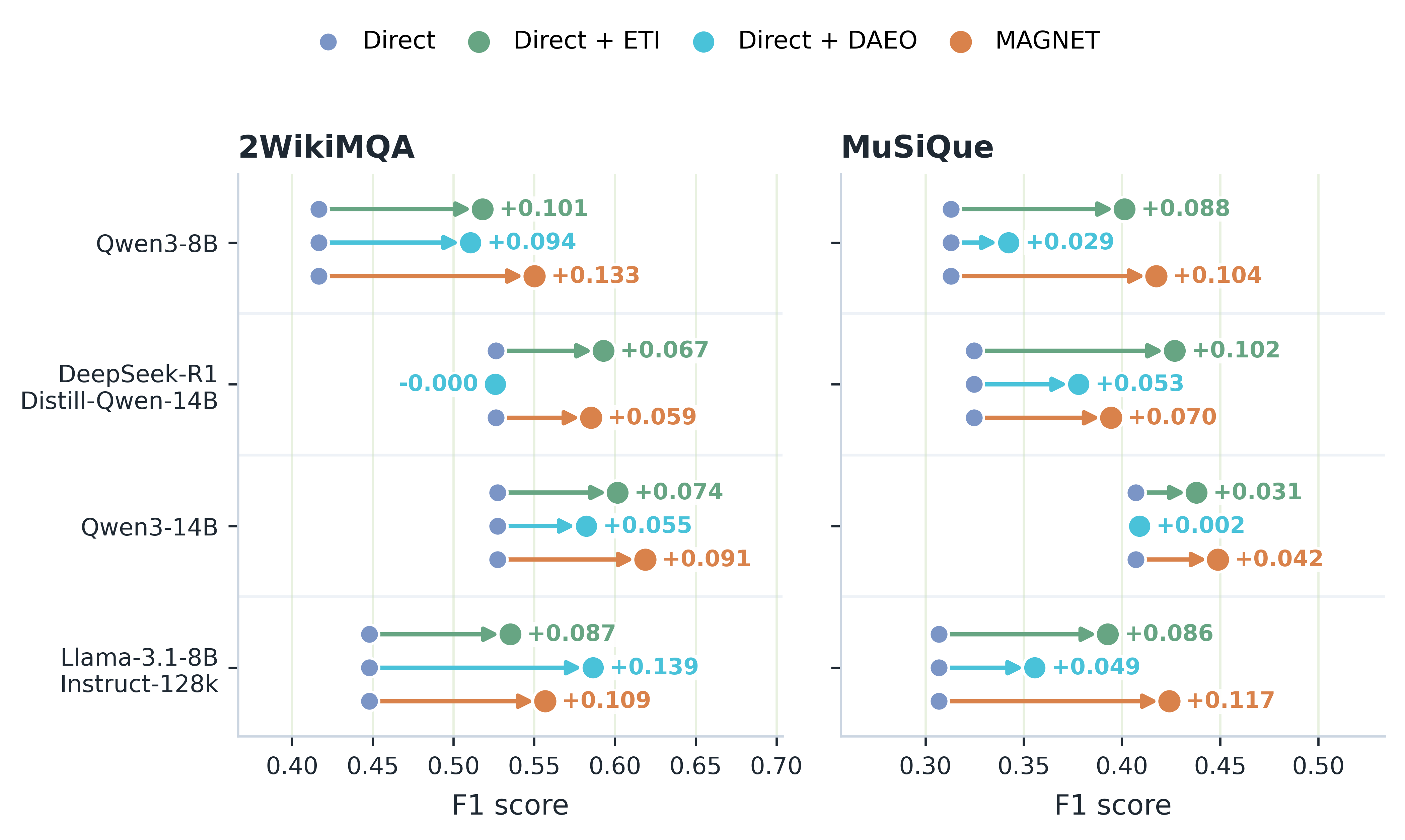}
\caption{Ablation of MAGNET: Direct (original order), Direct+DAEO (reordered), and Direct+ETI (trace injected).}
\label{fig:ablation}
\end{figure}

\noindent\textbf{Ablation Study.}
We isolate the two context-construction operations through which PCEH outputs affect the final answer: Dependency-Aligned Evidence Ordering (DAEO) and Evidence-Trace Injection (ETI). 
Direct+DAEO exposes the PCEH-selected passage groups through passage ordering, whereas Direct+ETI retains the original Direct passage order and exposes the grounded evidence states through trace injection. The full MAGNET configuration enables both operations.
Figure~\ref{fig:ablation} shows that Direct+DAEO improves F1 in most settings and is essentially unchanged in the remaining DeepSeek-R1 setting on 2WikiMQA, with an average gain of 5.26 F1 points. 
Direct+ETI improves all eight settings by 3.1--10.2 points, averaging 7.95 points. 
The full MAGNET configuration also improves all eight settings and achieves the largest average gain of 9.07 points, with per-setting improvements ranging from 4.2 to 13.3 points. 
MAGNET performs best in five settings, while ETI alone performs best in the two DeepSeek-R1 settings and DAEO alone performs best with Llama-3.1-8B on 2WikiMQA. These results show that both operations are effective and that their combination is strongest on average, although their effects are not strictly additive for every backbone and dataset.
Both operations expose the same underlying PCEH outputs rather than introducing independent evidence: DAEO changes the positions of complete passages, while ETI restates selected clues near the final question. Once one interface has made the relevant evidence sufficiently salient, the other may provide a redundant signal or amplify an imperfect clue or passage priority, depending on backbone sensitivity. Thus, combining DAEO and ETI provides the strongest and most robust improvement on average, although either operation can be more effective \mbox{for a particular backbone--dataset setting.}

\section{Related Work}

PRP~\cite{qin2024large} and RankGPT~\cite{sun2023chatgpt} obtain a
global passage order through pairwise or listwise generation. MAGNET instead
updates its evidence focus across decomposed reasoning hops without decoding
ranking decisions. ICR~\cite{chen2025attention} derives relevance scores from
calibrated attention in a single reranking pass against the original question.
QRHead~\cite{zhang-etal-2025-query-focused} and ReAttn~\cite{tian2026reattn} both exploit attention mechanisms to rerank context, but they are not designed for multi-hop QA scenarios.
AttnRank~\cite{yi-etal-2026-attention} places relevant documents in high-attention
positions, a position-aware property already covered by DAEO.

IRCoT~\cite{trivedi2023interleaving} adapts retrieval through autoregressively generated reasoning steps. 
GenSco~\cite{fazili2024gensco} aligns passages with predicted subquestions
using an auxiliary scoring LLM. 
IterCOMP~\cite{yun-kim-2026-itercomp} belongs to a different prompt-compression paradigm rather than the evidence-organization paradigm considered here.

Contextual Passage Utility~\cite{jain-garimella-2025-modeling},
Search-in-Context~\cite{chen-etal-2025-search}, and QD-based
RAG~\cite{ammann2025question} require offline training or embedding-based
components and therefore fall outside our training-free reranking comparison.
On the serving side, vLLM~\cite{kwon2023pagedattention} and
FlashAttention-3~\cite{shah2024flashattention3} avoid materializing attention weights;
Flash-LSE bridges this gap for attention-based reranking.

\section{Conclusion}

In this paper, we introduced MAGNET, which conditions attention-based evidence selection at each hop on grounded clues from previous hops, enabling adaptive evidence organization without repeated rationale generation. Across four LLMs and two widely used multi-hop QA datasets, MAGNET Pareto-dominates existing approaches in most cases.
\section*{Acknowledgments}
\begin{samepage}
This work was partly supported by the National Natural Science Foundation of China (Grant No.~62502119), Shenzhen Science and Technology Program (Grant No.~ZDYJ20260630144203003).
\par
\end{samepage}

\bibliography{aaai2027}

\clearpage
\onecolumn
\appendix
\raggedbottom
\makeatletter
\def\section{\@startsection{section}{1}{\z@}
  {-2.0ex plus -0.5ex minus -.2ex}
  {3pt plus 2pt minus 1pt}
  {\Large\bfseries\raggedright}}
\makeatother
\setcounter{secnumdepth}{2} 
\numberwithin{figure}{section}
\numberwithin{table}{section}
\numberwithin{equation}{section}
\renewcommand{\figurename}{Fig.}
\captionsetup{
  font={small,it},
  labelfont={bf,up},
  labelsep=period,
  justification=justified,
  singlelinecheck=false,
  skip=6pt
}

\section{Pseudocode of MAGNET}

Algorithm~\ref{alg:magnet} summarizes MAGNET in three stages: it constructs
the subquestion structure, performs PCEH through SCAS-based evidence selection
and progressive pool updates, and constructs the final passage and evidence-trace
layouts. DAEO and ETI serialize the passage groups and grounded evidence
states into the reasoning-compatible layouts shown in
Figure~\ref{fig:method}.

\SetAlgoCaptionSeparator{\ }
\SetKwInput{KwIn}{Input}
\SetKwInput{KwOut}{Output}
\SetKw{KwRet}{return}
\SetKwComment{Stage}{// }{}
\DontPrintSemicolon

\begin{algorithm}[H]
\footnotesize
\caption{MAGNET Evidence-Organization Pipeline}
\label{alg:magnet}
\KwIn{Passages $\mathcal{P}$, multi-hop question $q$,
passages per hop $K_d$}
\KwOut{Ordered passages $\mathcal{P}^{\star}$ and
trace-augmented question $q^{\star}$}

\Stage{\textit{I. Question decomposition}}
$\langle q_1,\ldots,q_m\rangle\leftarrow
  \textsc{Validate}(\textsc{Decompose}(q))$
  \tcp*[r]{serialized LLM output; $q_m=q$}
$\mathcal{R}\leftarrow\{1,\ldots,|\mathcal{P}|\}$
  \tcp*[r]{remaining passage indices}
$\mathcal{B}\leftarrow[\ ]$
  \tcp*[r]{hop-specific selected passage batches}
$\mathcal{S}\leftarrow\{\}$\;
$\mathcal{G}\leftarrow[\ ]$
  \tcp*[r]{subquestion--state pairs}

\Stage{\textit{II. Progressively conditioned evidence highlighting (PCEH)}}
\For{$t\leftarrow1$ \KwTo $m-1$}{
  \eIf{$t=1$}{
    $r_t\leftarrow q_t$\;
  }{
    $r_t\leftarrow
      \textsc{Concat}(q_{t-1},\mathcal{S}[t-1],q_t)$\;
  }

  $(\pi_t,\mathbf{a}_t)\leftarrow
    \textsc{SCAS}(r_t,\mathcal{P}[\mathcal{R}])$\;

  $\mathcal{Z}_t\leftarrow\textsc{TopK}(\pi_t,K_d)$\;

  $\mathcal{S}[t]\leftarrow
    \textsc{BestSentencePerDoc}
    (\mathcal{P}[\mathcal{Z}_t],\mathbf{a}_t)$\;

  $\mathcal{B}.\textsc{append}\!\left(
    \textsc{Reverse}(\mathcal{Z}_t)
  \right)$\;

  $\mathcal{R}\leftarrow
    \mathcal{R}\setminus\mathcal{Z}_t$\;

  $\mathcal{G}.\textsc{append}([q_t;\mathcal{S}[t]])$\;
}

\eIf{$m=1$}{
  $r_m\leftarrow q_m$\;
}{
  $r_m\leftarrow
    \textsc{Concat}(q_{m-1},\mathcal{S}[m-1],q_m)$\;
}

$(\pi_m,\mathbf{a}_m)\leftarrow
  \textsc{SCAS}(r_m,\mathcal{P}[\mathcal{R}])$\;
$\mathcal{Z}_m\leftarrow\textsc{TopK}(\pi_m,K_d)$\;
$\mathcal{S}[m]\leftarrow
  \textsc{BestSentencePerDoc}
  (\mathcal{P}[\mathcal{Z}_m],\mathbf{a}_m)$\;
$\mathcal{G}.\textsc{append}([q_m;\mathcal{S}[m]])$\;

\Stage{\textit{III. Dependency-aligned ordering and evidence-trace injection}}
$\pi_{\mathrm{rem}}\leftarrow\textsc{Reverse}(\pi_m)$\;

$\pi_{\mathrm{selected}}\leftarrow
  \displaystyle
  \big\Vert_{B\in\textsc{Reverse}(\mathcal{B})}B$
  \tcp*[r]{reverse the intermediate-hop batch sequence}

$\mathcal{P}^{\star}\leftarrow
  \mathcal{P}\!\left[
    \pi_{\mathrm{rem}}\Vert\pi_{\mathrm{selected}}
  \right]$\;

$\tau\leftarrow
  \displaystyle
  \big\Vert_{g\in\textsc{Reverse}(\mathcal{G})}g$
  \tcp*[r]{reasoning-compatible trace serialization}

$q^{\star}\leftarrow
  [\textsc{ReasoningTrace}(\tau);q]$\;

\KwRet{$\mathcal{P}^{\star},q^{\star}$}
\end{algorithm}

\section{Additional Experimental Results}

\subsection{End-to-End QA Results}
\label{app:e2e_results}

\begin{center}
\begin{minipage}{\linewidth}
\centering
\footnotesize
\begin{tabular}{@{}p{0.20\linewidth}@{}*{2}{>{\centering\arraybackslash}p{0.135\linewidth}@{}}
  @{\hspace{0.06\linewidth}}
  p{0.20\linewidth}@{}*{2}{>{\centering\arraybackslash}p{0.135\linewidth}@{}}}
\toprule
\textbf{Method} & \textbf{2WikiMQA} & \textbf{MuSiQue} &
\textbf{Method} & \textbf{2WikiMQA} & \textbf{MuSiQue} \\
\midrule
\multicolumn{3}{@{}l@{\hspace{0.06\linewidth}}}{\textbf{DeepSeek-R1-Distill-Qwen-14B}} &
\multicolumn{3}{l@{}}{\textbf{Qwen3-8B}} \\
Direct & 0.5262 & 0.3248 &
Direct & 0.4166 & 0.3131 \\
PRP & 0.5050 & 0.3228 &
PRP & 0.4424 & 0.3110 \\
RankGPT & 0.5490 & 0.3580 &
RankGPT & 0.4830 & 0.3214 \\
GenSco & 0.3825 & 0.2230 &
GenSco & 0.3266 & 0.2143 \\
ICR & 0.5500 & 0.3260 &
ICR & 0.4770 & 0.3320 \\
IRCoT & 0.5610 & 0.3899 &
IRCoT & \textbf{0.5812} & 0.3947 \\
CoRe & 0.4505 & 0.3207 &
CoRe & 0.4985 & 0.1935 \\
\textbf{MAGNET (Ours)} & \textbf{0.5851} & \textbf{0.3945} &
\textbf{MAGNET (Ours)} & 0.5501 & \textbf{0.4175} \\

\midrule
\multicolumn{3}{@{}l@{\hspace{0.06\linewidth}}}
{\textbf{Llama-3.1-8B-Instruct}} &
\multicolumn{3}{l@{}}{\textbf{Qwen3-14B}} \\

Direct & 0.4478 & 0.3069 &
Direct & 0.5274 & 0.4070 \\
PRP & 0.4745 & 0.3520 &
PRP & 0.5377 & 0.4238 \\
RankGPT & 0.4666 & 0.3315 &
RankGPT & 0.5760 & 0.4460 \\
GenSco & 0.3189 & 0.1399 &
GenSco & 0.2985 & 0.1418 \\
ICR & 0.5020 & 0.3420 &
ICR & 0.5610 & 0.3970 \\
IRCoT & 0.5388 & 0.3945 &
IRCoT & 0.5844 & 0.4372 \\
CoRe & 0.4659 & 0.3306 &
CoRe & 0.5572 & 0.3948 \\
\textbf{MAGNET (Ours)} & \textbf{0.5567} & \textbf{0.4241} &
\textbf{MAGNET (Ours)} & \textbf{0.6187} & \textbf{0.4489} \\
\bottomrule
\end{tabular}
\captionof{table}{End-to-end QA results on two LongBench multi-hop datasets. We report F1
scores, and the best result under each backbone and dataset is shown in bold.}
\label{tab:main_results}
\end{minipage}
\end{center}

Table~\ref{tab:main_results} presents the end-to-end QA F1 scores.
MAGNET outperforms the direct long-context baseline in all eight
backbone--dataset configurations, with an overall average improvement of
9.07 F1 points. Averaged over the two datasets, the gains are 6.43, 11.90,
11.31, and 6.66 points for DeepSeek-R1, Qwen3-8B, Llama-3.1-8B, and
Qwen3-14B, respectively.

\textbf{Performance across Backbones and Datasets:}
MAGNET achieves the best F1 score among all evaluated methods in seven of
the eight configurations. It ranks first across all four backbones on
MuSiQue, scoring 0.3945, 0.4175, 0.4241, and 0.4489 with DeepSeek-R1,
Qwen3-8B, Llama-3.1-8B, and Qwen3-14B, respectively. On 2WikiMQA, it
ranks first with DeepSeek-R1 (0.5851), Llama-3.1-8B (0.5567), and
Qwen3-14B (0.6187); its largest gain over Direct is 13.35 points with
Qwen3-8B.

\textbf{Summary:}
These results show that MAGNET's evidence-conditioned reranking and progressive
selection consistently improve long-context QA over direct inference,
while attaining the strongest overall result in nearly all
evaluated backbone--dataset configurations.

\subsection{End-to-End Latency Breakdown}
\label{app:latency_breakdown}

\begin{center}
\begin{minipage}{0.96\linewidth}
\centering
\includegraphics[width=\linewidth]{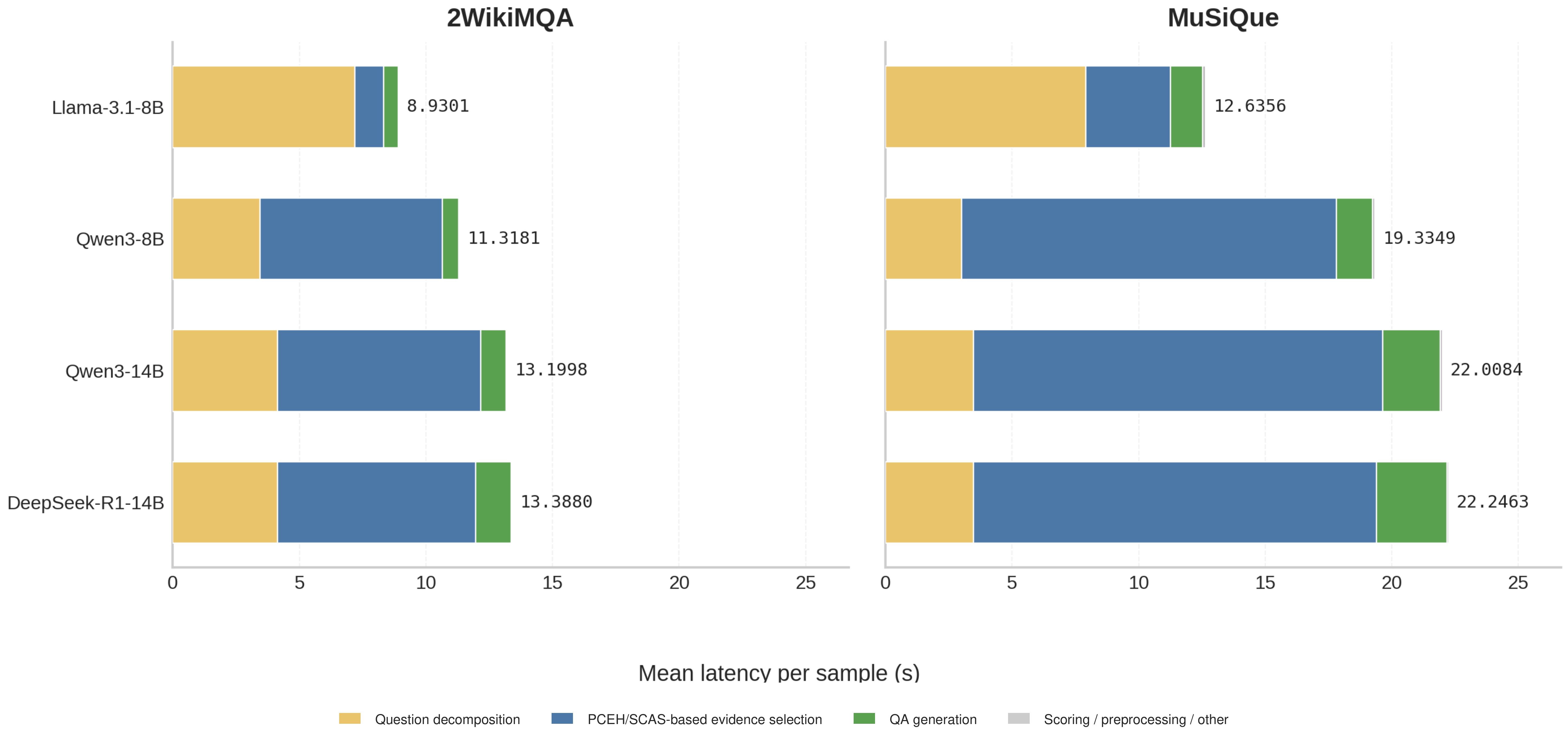}
\captionof{figure}{End-to-end latency breakdown of MAGNET on 2WikiMQA and MuSiQue across
four backbone LLMs.}
\label{fig:latency_breakdown}
\end{minipage}
\end{center}

Figure~\ref{fig:latency_breakdown} decomposes MAGNET's end-to-end
latency into question decomposition, PCEH/SCAS-based evidence selection, QA
generation and scoring, preprocessing, and other overhead. The total latency
ranges from 8.93 to 13.39 seconds per sample on 2WikiMQA and from 12.64 to
22.25 seconds on MuSiQue. PCEH/SCAS-based evidence selection is the dominant
component for the Qwen3 and DeepSeek-R1 configurations, whereas question
decomposition accounts for the largest share with Llama-3.1-8B. Profiling
indicates that Llama's higher generation latency mainly results from its lower
decoding throughput in our Hugging Face and FlashAttention-2 environment,
rather than additional MAGNET processing or a larger decomposition. For every
configuration, question decomposition is performed by the same backbone model
used for answer generation, and its latency is included in the reported total.
The remaining components contribute relatively little latency across all
configurations.

\subsection{Evidence Organization Analysis}
\label{app:evidence}

We provide a more detailed breakdown of the evidence-organization results reported in the main
paper. The analysis covers four backbone models and groups MuSiQue questions by their
required number of reasoning hops. We compare MAGNET with ICR, RankGPT, and IRCoT using
SeqNDCG@5, OrderedChain@5, OrderCorrectRate, OrderInversions, and Recall@5.

\subsubsection{Sequence-Aware Evaluation Metrics}

Standard Recall treats retrieved evidence as an unordered set and therefore cannot reveal
whether required earlier evidence appears before later evidence. Let
$G=[g_1,\ldots,g_h]$ be the annotated evidence sequence and
$R=[r_1,\ldots,r_n]$ the retrieved best-first ranking. We use
$R_{1:k}=[r_1,\ldots,r_k]$ and set $\operatorname{rank}(g_i)=\infty$ when $g_i$ is missing.

\begin{center}
\small
\setlength{\tabcolsep}{8pt}
\renewcommand{\arraystretch}{1.35}
\begin{tabular}{p{0.22\linewidth}p{0.70\linewidth}}
\toprule
\textbf{Metric} & \textbf{Definition and interpretation} \\
\midrule
\textbf{Recall@k $\uparrow$}\newline
\emph{Unordered coverage}
& $\displaystyle \operatorname{Recall@k}=\frac{|R_{1:k}\cap G|}{|G|}$\newline
Measures gold-evidence coverage in the top-$k$ results without considering relative order. \\
\addlinespace
\textbf{OrderedChain@k $\uparrow$}\newline
\emph{Complete-chain recovery}
& $\displaystyle \operatorname{OrderedChain@k}=\mathbb{1}
  [G\subseteq R_{1:k}\land \operatorname{rank}(g_1)<\cdots<\operatorname{rank}(g_h)]$\newline
Requires the complete annotated sequence to occur within the top-$k$ results in the
annotated order. \\
\addlinespace
\textbf{SeqNDCG@k $\uparrow$}\newline
\emph{Sequence-aware ranking}
& $\displaystyle \operatorname{rel}(r_i)=
  \begin{cases}
  3, & r_i=g_j\text{ and }g_1,\ldots,g_{j-1}\text{ appeared earlier},\\
  0, & \text{otherwise},
  \end{cases}$
  $\displaystyle \quad \operatorname{SeqNDCG@k}=\frac{\operatorname{DCG@k}}
  {\operatorname{IDCG@k}}.$\newline
Later evidence receives zero relevance when required earlier evidence has not appeared. \\
\addlinespace
\textbf{OrderCorrectRate $\uparrow$}\newline
\emph{Global correctness}
& $\displaystyle \operatorname{OrderCorrectRate}=
  \mathbb{1}[\operatorname{rank}(g_1)<\cdots<\operatorname{rank}(g_h)]$\newline
Tests relative-order correctness in the full retrieved ranking, independent of top-$k$. \\
\addlinespace
\textbf{OrderInversions $\downarrow$}\newline
\emph{Pairwise errors}
& $\displaystyle \operatorname{OrderInversions}=\sum_{i<j}
  \mathbb{1}[\operatorname{rank}(g_i)>\operatorname{rank}(g_j)]$\newline
Counts inverted pairs in the annotated sequence; the maximum is $h(h-1)/2$. \\
\bottomrule
\end{tabular}
\end{center}

\begin{center}
\begin{minipage}{0.96\linewidth}
\centering
\includegraphics[width=\linewidth]{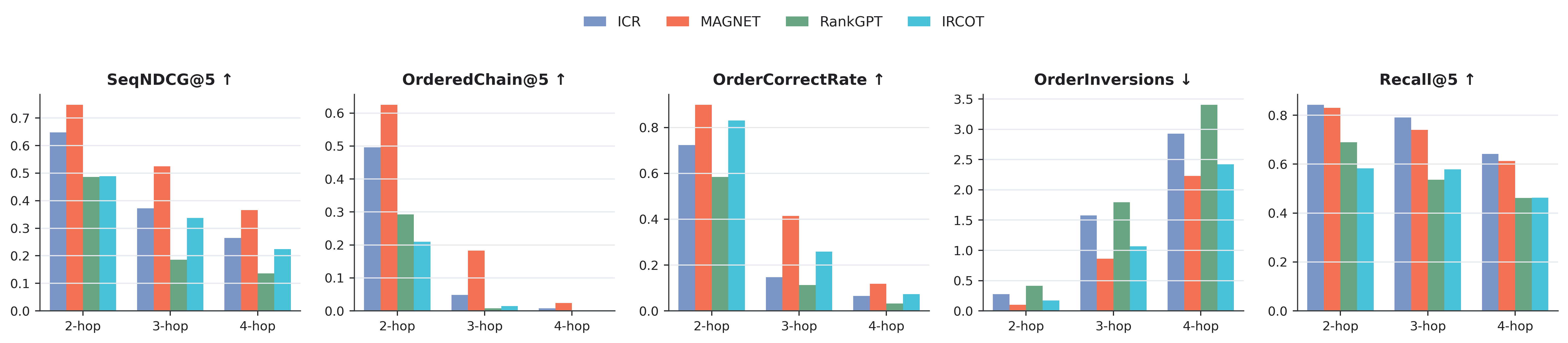}
\captionof{figure}{Hop-wise macro-average evidence-organization results on MuSiQue across four
backbone models. Higher values are better except for OrderInversions, where lower is
better.}
\label{fig:appendix_ordering_by_hop}
\end{minipage}
\end{center}

\begin{center}
\begin{minipage}{0.96\linewidth}
\centering
\includegraphics[width=\linewidth]{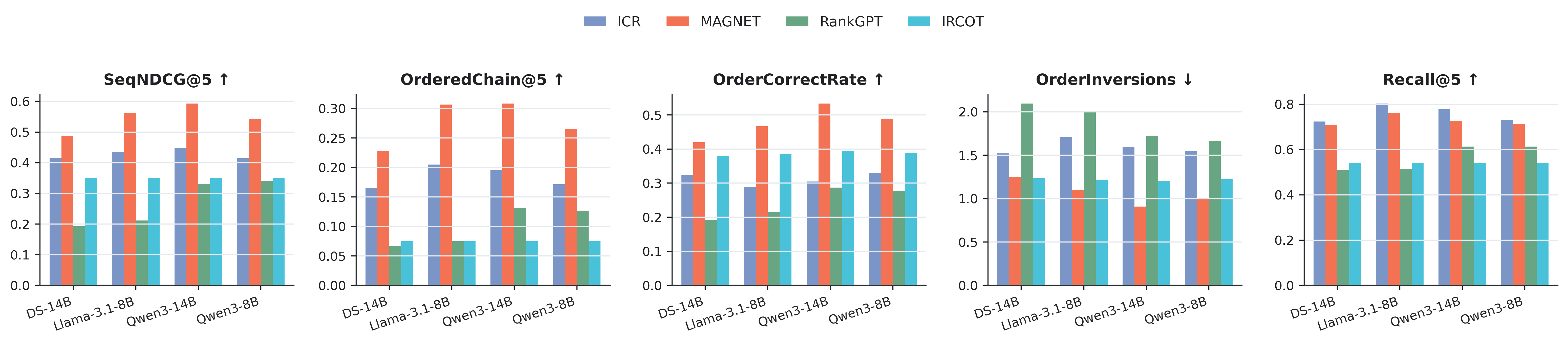}
\captionof{figure}{Model-wise macro-average evidence-organization results on MuSiQue over the 2-, 3-,
and 4-hop subsets. DS-14B denotes DeepSeek-R1-Distill-Qwen-14B. Lower is better for
OrderInversions and higher is better for all other metrics.}
\label{fig:appendix_ordering_by_model}
\end{minipage}
\end{center}

\begin{center}
\begin{minipage}{0.96\linewidth}
\centering
\includegraphics[width=\linewidth]{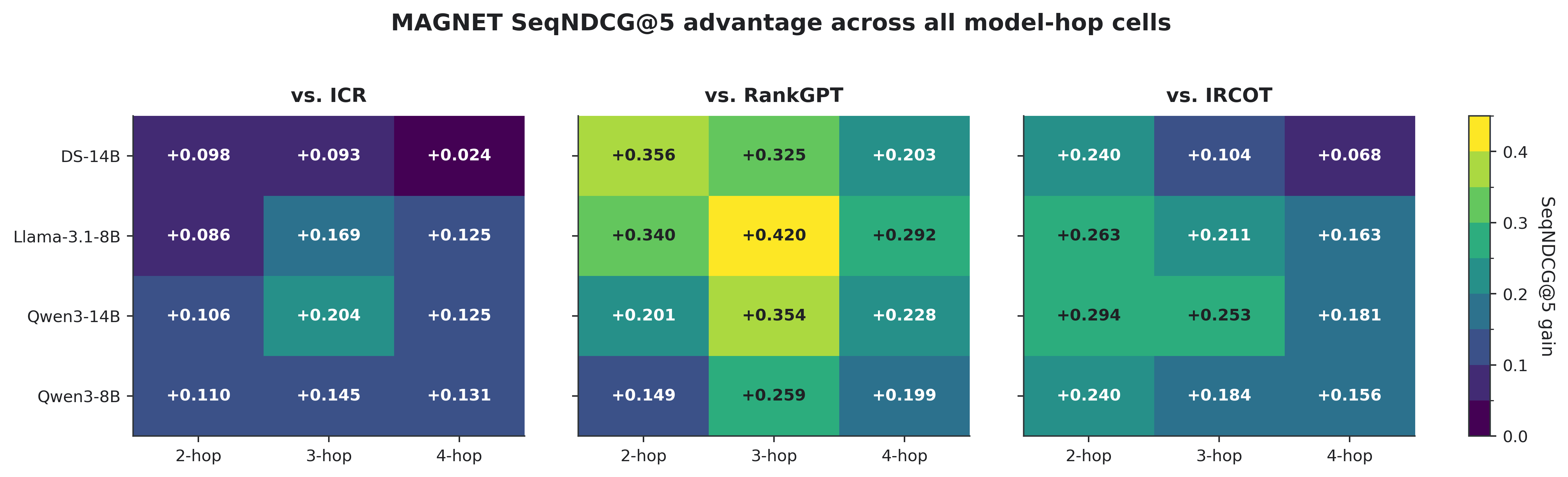}
\captionof{figure}{Absolute SeqNDCG@5 gains of MAGNET over ICR, RankGPT, and IRCoT for every
MuSiQue model--hop configuration. Positive values indicate an advantage for MAGNET.}
\label{fig:appendix_seqndcg_advantage}
\end{minipage}
\end{center}

\FloatBarrier

\begin{center}
\begin{minipage}{\linewidth}
\centering
\footnotesize
\setlength{\tabcolsep}{6pt}
\begin{tabular}{lrrrrrr}
\toprule
\textbf{Method} & \textbf{SeqNDCG@5 $\uparrow$}
& \textbf{OrderedChain@5 $\uparrow$} & \textbf{OrderCorrectRate $\uparrow$}
& \textbf{OrderInversions $\downarrow$} & \textbf{Recall@5 $\uparrow$}
& \textbf{$\Delta$Seq vs. ICR} \\
\midrule
ICR & 0.428 & 18.4\% & 31.2\% & 1.59 & \textbf{75.9\%} & +0.000 \\
\textbf{MAGNET} & \textbf{0.546} & \textbf{27.7\%}
& \textbf{47.7\%} & \textbf{1.06} & 72.8\% & \textbf{+0.118} \\
RankGPT & 0.269 & 10.0\% & 24.3\% & 1.87 & 56.2\% & -0.159 \\
IRCoT & 0.350 & 7.5\% & 38.7\% & 1.22 & 54.1\% & -0.078 \\
\bottomrule
\end{tabular}
\captionof{table}{Global macro-average evidence-organization results on MuSiQue across four
backbone models and the 2-, 3-, and 4-hop subsets. Bold values indicate the best result
for each metric, and the shaded row denotes MAGNET.}
\label{tab:appendix_global_macro_ordering}
\end{minipage}
\end{center}

\begin{center}
\begin{minipage}{\linewidth}
\centering
\footnotesize
\setlength{\tabcolsep}{8pt}
\begin{tabular}{llrrrr}
\toprule
\textbf{Hop} & \textbf{Method} & \textbf{SeqNDCG@5 $\uparrow$}
& \textbf{OrderedChain@5 $\uparrow$} & \textbf{OrderInversions $\downarrow$}
& \textbf{Recall@5 $\uparrow$} \\
\midrule
2-hop & ICR & 0.648 & 49.6\% & 0.28 & \textbf{84.2\%} \\
& \textbf{MAGNET} & \textbf{0.748} & \textbf{62.5\%} & \textbf{0.10} & 83.1\% \\
& RankGPT & 0.486 & 29.2\% & 0.42 & 68.9\% \\
& IRCoT & 0.489 & 21.0\% & 0.17 & 58.2\% \\
\midrule
3-hop & ICR & 0.372 & 4.9\% & 1.58 & \textbf{79.1\%} \\
& \textbf{MAGNET} & \textbf{0.525} & \textbf{18.2\%} & \textbf{0.86} & 74.0\% \\
& RankGPT & 0.185 & 0.8\% & 1.79 & 53.6\% \\
& IRCoT & 0.337 & 1.5\% & 1.07 & 57.8\% \\
\midrule
4-hop & ICR & 0.265 & 0.8\% & 2.93 & \textbf{64.2\%} \\
& \textbf{MAGNET} & \textbf{0.366} & \textbf{2.4\%} & \textbf{2.23} & 61.3\% \\
& RankGPT & 0.136 & 0.0\% & 3.40 & 46.2\% \\
& IRCoT & 0.224 & 0.0\% & 2.42 & 46.2\% \\
\bottomrule
\end{tabular}
\captionof{table}{Hop-wise macro-average evidence-organization results on MuSiQue over four
backbone models. Bold values indicate the best result within each reasoning depth, and
shaded rows denote MAGNET.}
\label{tab:appendix_hop_macro_ordering}
\end{minipage}
\end{center}

\FloatBarrier

\section{Implementation Details of MAGNET}

\subsection{SCAS Attention Aggregation}

Let \(A_{j,t}^{(\ell,h)}\) denote the causal attention assigned by query token
\(j\) to an earlier passage token \(t\) at layer \(\ell\) and attention head
\(h\). For a model with \(L\) layers and \(M\) attention heads per layer, SCAS
computes
\begin{equation}
a_{i,t}
=
\frac{1}{LM|T(r_i)|}
\sum_{\ell=1}^{L}
\sum_{h=1}^{M}
\sum_{j\in T(r_i)}
A_{j,t}^{(\ell,h)}.
\label{eq:appendix_scas_attention}
\end{equation}
Thus, \(a_{i,t}\) averages the attention received by token \(t\) from the
complete hop-conditioned query across all query tokens, layers, and heads.
At hop \(i\), the passage tokens \(t\) are drawn only from the current
remaining pool \(\mathcal{R}_i\).
The content-free score \(a_{\emptyset,t}\) is computed using the identical
aggregation after replacing \(r_i\) with ``N/A''.

\subsection{Decomposition and Preprocessing Details}

\noindent\textbf{Decomposition model.}
For each experimental configuration, question decomposition is performed once
by the same backbone model used for answer generation. All backbone models use
the decomposition instruction reported in Appendix~\ref{app:instructions} and the same decoding
protocol. The model returns a serialized subquestion sequence whose final
element is the original input question.

\noindent\textbf{Fine-grained evidence extraction.}
Each candidate passage is segmented into sentences before SCAS-based evidence
extraction. The resulting character spans are mapped to model-token spans
using tokenizer offset mappings. PCEH retains the single highest-scoring
sentence from each selected passage, corresponding to \(K_s=1\) throughout
our experiments.

\section{Instructions}
\label{app:instructions}

\subsection{Subquestion Decomposition Instruction}

We use the instruction below to convert each input question into a serialized
subquestion sequence. The prompt is reproduced verbatim from the evaluated
implementation, including its legacy \texttt{question\_tree} JSON field name.
The placeholder \texttt{\{USER\_QUERY\}} is replaced by the question for each
instance.

\begin{promptbox}
\begin{lstlisting}[
  basicstyle=\footnotesize\rmfamily,
  numbers=none,
  frame=none,
  xleftmargin=0pt,
  aboveskip=0pt,
  belowskip=0pt,
  columns=fullflexible,
  keepspaces=true,
  breaklines=true]
# Role
You are an NLP specialist. Decompose a multi-hop question into sub-questions for an iterative retrieval system.

# Goal
Use the minimum number of hops needed to answer the question. Prefer 2-3 hops; hard cap is 5 hops.

# Rules
1. Minimum hops, not maximum fragmentation: Merge steps when possible. Do NOT split one English sentence into word/phrase fragments.
2. Complete searchable questions: Every sub-question must be a full question (typically ending with `?`), at least 5 words, and understandable without placeholders like `[X]`, `step 1`, or `previous answer`.
3. Anchor entities: Repeat key entities from earlier hops so each sub-question stays self-contained for retrieval.
4. Linear chain: Use a simple dependency chain `1 -> 2 -> ... -> final`. Each node depends only on the immediately previous node unless truly independent.
5. Final node: The last node must have `is_final_answer: true`, and its `question` must be exactly the original User Question (same wording).

# Forbidden outputs (critical failures)
- Fragment nodes such as: `What was the person`, `who provided evidence`, `the neutron`, `was formed`, `is located`.
- More than 5 nodes in `question_tree`.
- Placeholder references such as `he`, `it`, `the answer from step 1`.
- Duplicated or near-duplicated intermediate hops (e.g., `Who is the mother of the mother of the mother of ...` when one hop suffices).

# Output format (STRICT)
- Return ONLY a valid JSON object.
- Do NOT wrap in markdown code blocks.
- Start with `{` and end with `}`.
- Never return null for `question_tree`.
- `question_tree` length must satisfy: `1 <= len(question_tree) <= 5`.
- If your first decomposition has more than 5 steps, you MUST merge adjacent intermediate steps and regenerate until the final output is <= 5.
- Before output, do this self-check:
  1) count nodes
  2) if count > 5, compress and recount
  3) output only when count <= 5

# Good example
User Question: Where was the wife of Francis I Rakoczi born?
Output:
{
  "question_tree": [
    {"id": 1, "dependencies": [],
     "question": "Who was the wife of Francis I Rakoczi?",
     "is_final_answer": false},
    {"id": 2, "dependencies": [1],
     "question": "Where was the wife of Francis I Rakoczi born?",
     "is_final_answer": true}
  ]
}

# Bad example (DO NOT imitate)
User Question: What was the person who provided evidence to suggest the existence of the neutron a participant of?
BAD Output:
{
  "question_tree": [
    {"id": 1, "dependencies": [], "question": "What was the person", "is_final_answer": false},
    {"id": 2, "dependencies": [1], "question": "who provided evidence", "is_final_answer": false},
    {"id": 3, "dependencies": [2], "question": "to suggest the existence of the neutron", "is_final_answer": false}
  ]
}

GOOD Output:
{
  "question_tree": [
    {"id": 1, "dependencies": [],
     "question": "Who provided evidence to suggest the existence of the neutron?",
     "is_final_answer": false},
    {"id": 2, "dependencies": [1],
     "question": "What was the person who provided evidence to suggest the existence of the neutron a participant of?",
     "is_final_answer": true}
  ]
}

# Real Task
User Question: {USER_QUERY}
Output:
\end{lstlisting}
\end{promptbox}

\Needspace{8\baselineskip}
\subsection{LongBench Answer Generation Instruction}

For all LongBench evaluations, we use a fixed instruction to constrain the model to return
only the final answer. The prefix is placed before the given passages, and the suffix is
appended after the instance question.

\begin{promptbox}
\begin{lstlisting}[
  basicstyle=\small\rmfamily,
  numbers=none,
  frame=none,
  xleftmargin=0pt,
  aboveskip=0pt,
  belowskip=0pt,
  columns=fullflexible,
  keepspaces=true,
  breaklines=true]
Prefix:
Answer the question based on the given passages. Only give me the answer and do not output any other words.

The following are given passages.

Suffix:
Answer:
\end{lstlisting}
\end{promptbox}

\end{document}